\documentclass[lettersize,journal]{IEEEtran}
\usepackage{amsmath,amsfonts}
\usepackage{algorithmic}
\usepackage{algorithm}
\usepackage{array}
\usepackage[caption=false,font=normalsize,labelfont=sf,textfont=sf]{subfig}
\usepackage{textcomp}
\usepackage{stfloats}
\usepackage{url}
\usepackage{verbatim}
\usepackage{graphicx}
\usepackage{cite}
\usepackage{booktabs}
\usepackage{placeins}
\usepackage{pifont}

\newcommand{\xmark}{\ding{55}}
\begin{document}
\raggedbottom

\title{MDGS: Leveraging Temporal Consistency through Motion Dictionary Learning for Dynamic Gaussian Splatting}


\author{The Hiep Nguyen, Thanh Trieu Le Vo, Minh Phuc Nguyen, Duc Dung Nguyen
\thanks{AITech Lab., Ho Chi Minh City University of Technology (HCMUT), and Vietnam National University Ho Chi Minh City (VNUHCM), Ho Chi Minh City, Vietnam}
}



\maketitle

\begin{abstract}
Dynamic Gaussian Splatting has recently emerged as a high-performance paradigm for the real-time reconstruction and rendering of non-rigid scenes. Despite its potential, existing methodologies for autonomous driving often necessitate costly manual 3D annotations, such as bounding box priors and object tracks, to supervise motion decomposition. Conversely, contemporary self-supervised alternatives frequently rely on redundant motion parameterizations and uniform temporal modeling, which fail to prioritize capacity for highly dynamic frames. To address these limitations, we introduce MDGS, a self-supervised framework that represents object motion through a learnable shared dictionary of piecewise cubic Bézier motion primitives. Within this architecture, each Gaussian adaptively selects a sparse combination of primitives via a lightweight routing network. We further introduce learnable temporal knot reparameterization to adaptively allocate temporal modeling capacity to difficult time intervals during optimization. Finally, we propose a geometry-aware pseudo-view augmentation strategy that synthesizes intermediate supervisory views via depth warping and pose interpolation, improving training robustness under sparse viewpoint and temporal coverage. 
\end{abstract}


\section{Introduction}
\label{sec:intro}
\IEEEPARstart{R}{econstructing} and rendering dynamic street scenes is a core capability for autonomous driving, and robotics\cite{ad_gs, lu2023urban, tancik2022block, street_gaussian, huang2024s3gaussian, bae2024per}. In such environments, the scene contains both a static background (roads, buildings, vegetation) and many moving objects (vehicles, pedestrians, cyclists), often under sparse viewpoint coverage and non-uniform motion patterns across time. Achieving high-fidelity novel view synthesis in this setting requires a representation that is both expressive for complex dynamics and efficient enough to scale to long sequences and large scenes.

3D Gaussian Splatting (3DGS) \cite{3dgs} has recently enabled real-time high-quality rendering by representing a scene as a set of anisotropic Gaussians optimized with differentiable rasterization. While 3DGS is highly effective for static scenes, extending it to dynamic scenes remains challenging due to the need to model time-varying geometry and appearance while maintaining computational efficiency. Among recent dynamic extensions\cite{street_gaussian, lu2023urban, ma2025beziergs, ren2024unigaussian, liu2024modgs, seidenschwarz2025dynomo, wang2025shape}, AD-GS \cite{ad_gs} introduces a principled motion decomposition that combines a global control signal with local temporal refinement, achieving strong performance on driving datasets such as Waymo\cite{waymo} and nuScenes\cite{nuscenes}. However, its global motion term is parameterized per Gaussian using a fixed sinusoidal basis, which can be redundant in practice: many Gaussians belonging to the same rigid object share highly correlated motion, yet are optimized with independent global coefficients. In addition, the temporal parameterization in existing pipelines \cite{ad_gs, ma2025beziergs} is typically uniform, allocating equal modeling capacity to all time intervals, even though motion complexity in driving scenes is highly non-uniform.

In this work, we revisit global motion modeling in dynamic Gaussian splatting and propose a structured alternative inspired by motion dictionary learning. Our key observation is that street scene dynamics exhibit repeated motion patterns: object trajectories are often smooth and can be described by a small number of reusable primitives. Rather than fitting fixed-frequency sinusoids independently per Gaussian, we learn a compact set of shared motion primitives and let each Gaussian select a sparse mixture through a routing network. This introduces an inductive bias toward object-level motion coherence while reducing redundant parameterization. Furthermore, we learn temporal knots to adaptively redistribute temporal resolution to difficult regions during optimization, and we propose a geometry-aware pseudo-view augmentation strategy that synthesizes intermediate supervisory views via pose interpolation and depth based warping to stabilize training under sparse coverage. Finally, we summarize our contributions as follows:
\begin{itemize}
    \item \textbf{Motion Dictionary Learning.}
    We replace the per-Gaussian global sinusoidal motion term in AD-GS with a shared dictionary of piecewise cubic Bézier motion primitives, selected via sparse top-K routing conditioned on Gaussian 3D position.
    \item \textbf{Learnable Temporal Knot Reparameterization.}
    We introduce a differentiable monotonic knot parameterization that adaptively allocates temporal modeling capacity to challenging time intervals during training.
    \item \textbf{Geometry-Aware Pseudo-View Augmentation.}
    We generate intermediate pseudo views using pose interpolation (SLERP) and scale-aligned depth warping with visibility masking, improving robustness and temporal stability.
\end{itemize}

\section{Related Work}
\label{sec:related}

\IEEEpubidadjcol

\textbf{Dynamic Neural Scene Representations.} Modeling dynamic scenes has been widely studied in neural rendering \cite{kundu2022panoptic, ost2021neural, chen2025s, turki2023suds, yang2023emernerf, fang2022fast}. Early works \cite{park2021nerfies, pumarola2021d, tretschk2021non, park2021hypernerf} extend NeRF \cite{nerf} by conditioning radiance fields on time and learning a deformation field that maps a canonical space to observations at each timestamp. Such formulations can represent complex non-rigid motion, but typically rely on large multilayer perceptron neural network and volumetric integration, making them computationally expensive and difficult to scale to long sequences and large outdoor environments. Subsequent approaches \cite{fridovich2023k, cao2023hexplane, chen2022tensorf, shao2023tensor4d, liu2023robust} introduce factorized motion fields, low-rank temporal decompositions, or explicit motion bases to improve efficiency, yet many still inherit the rendering cost and optimization complexity of volumetric neural fields. 

\textbf{3D Gaussian Splatting.} 3D Gaussian Splatting (3DGS) \cite{3dgs} represents a scene using a set of anisotropic 3D Gaussians. Unlike volumetric neural rendering \cite{nerf}, which requires dense ray-marching with hundreds of per-point MLP queries along each ray, 3DGS represents the scene with explicit, differentiable 3D Gaussian primitives that are projected and alpha-blended directly via a tile-based rasterizer, eliminating per-sample network evaluation and yielding significantly faster rendering and optimization. However, the original 3DGS formulation assumes static geometry and appearance, and extending it to dynamic scenes requires modeling time-varying Gaussian parameters under limited supervision and frequent occlusions. As a result, 4D-GS \cite{wu20244d} introduces a HexPlane-based encoder to capture scene dynamics. While HexPlane\cite{cao2023hexplane} performs strongly on object-centric benchmarks, its fixed-resolution Cartesian plane decomposition inherently assumes a bounded spatial volume, causing methods like 4D-GS \cite{wu20244d} that build on it to break down in outdoor driving scenarios due to the effectively unbounded spatial extent. 

\textbf{Driving Scene Reconstruction.} Recent advances in 3DGS-based for driving scene reconstruction have attracted considerable interest \cite{chen2026periodic, street_gaussian, zhou2024hugs, chen2024omnire, zhou2024drivinggaussian, ma2025beziergs}. StreetGaussians \cite{street_gaussian} handles static backgrounds and dynamic elements with separate spherical-harmonics representations but relies on optimizable tracked poses initialized from 3D object annotations, making its dynamic modeling accuracy directly bound to the quality of the initial pose tracking, whereas OmniRe \cite{chen2024omnire} further integrates static and dynamic reconstruction through a dynamic Gaussian scene-graph formulation, however, it does not explicitly model lighting effects and its rendering quality degrades noticeably as the novel viewpoint deviates laterally from the training trajectory. BézierGS \cite{ma2025beziergs} parameterizes dynamic Gaussian motion with Bézier trajectories by optimizing instance-level Bézier control points, and typically leverages additional 3D priors (3D boxes/tracks) to supervise dynamic regions, yet the reconstruction quality of such methods scales directly with annotation precision, constraining their applicability to large-scale scenes. These methods collectively \cite{street_gaussian, chen2024omnire, zhou2024drivinggaussian, ma2025beziergs} still depend on extra 3D annotations, which can be costly or impractical to obtain in many settings.

\textbf{Self-Supervised Dynamic Gaussian Splatting for Driving Scenes.} Recent methods \cite{ad_gs, huang2024s3gaussian, chen2026periodic, sun2025splatflow, peng2025desire} extend Gaussian splatting to dynamic environments without relying on manual 3D annotation or 3D supervision by introducing time-dependent motion and visibility modeling. AD-GS \cite{ad_gs} is a representative approach that decomposes Gaussian motion into a global component and a local component, where the global term is parameterized using fixed sinusoidal bases and the local term is represented by B-splines \cite{qin1998general}. This design is effective in large-scale driving scenes and leverages additional signals such as temporal visibility masks to mitigate occlusions. Nevertheless, two structural limitations motivate our work. First, the global sinusoidal coefficients are learned independently per Gaussian, which can be redundant because many Gaussians belonging to the same rigid object share highly correlated motion. Second, temporal segmentation is typically uniform, allocating equal modeling capacity to all time intervals despite highly non-uniform motion difficulty in real driving sequences. Our approach directly addresses these issues by introducing shared motion primitives with sparse routing and by learning temporal knot locations.

\begin{figure*}[!t]
    \centering
\includegraphics[width=\linewidth]{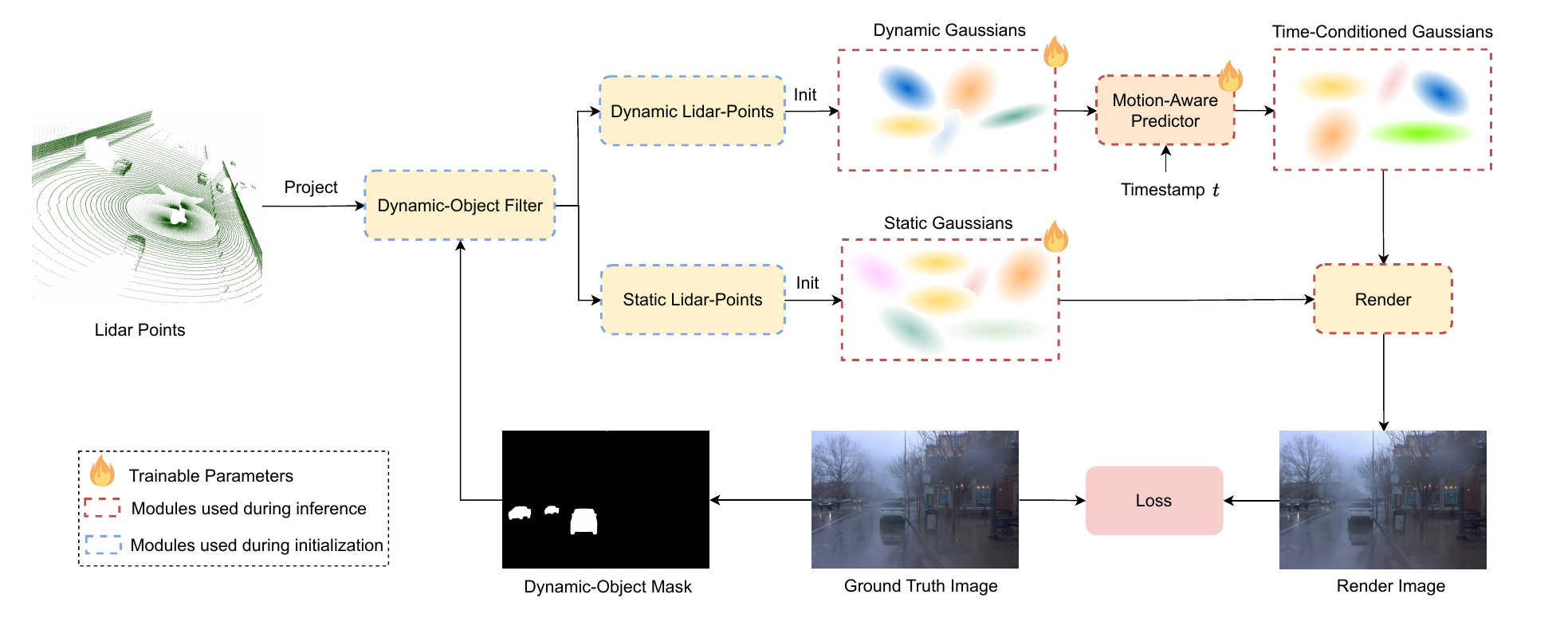}
    \caption{\textbf{Overall Workflow}. LiDAR points are projected to a dynamic-object mask and split into dynamic/static subsets to initialize dynamic and static Gaussians. Dynamic Gaussians are deformed by the motion-aware predictor at time $t$, then rendered together with static Gaussians and optimized using image reconstruction loss.}
    \label{overall_model}
\end{figure*}

\section{Method}
\label{sec:method}


We propose MDGS, a self-supervised dynamic Gaussian splatting framework that introduces a structured inductive bias for motion in driving scenes. As illustrated in Fig.~\ref{overall_model}, we initialize Gaussians from LiDAR points and split them into static and dynamic subsets using a dynamic-object mask. Static Gaussians remain time-invariant and directly represent background geometry, while dynamic Gaussians are passed to a motion-aware predictor to obtain time-conditioned positions before being jointly rendered with the static set via standard Gaussian rasterization. This design explicitly allocates modeling capacity to moving objects while keeping the dominant background stable, which improves optimization robustness under noisy self-supervision.

\begin{figure*}[!t]
    \centering
    \includegraphics[width=\linewidth]{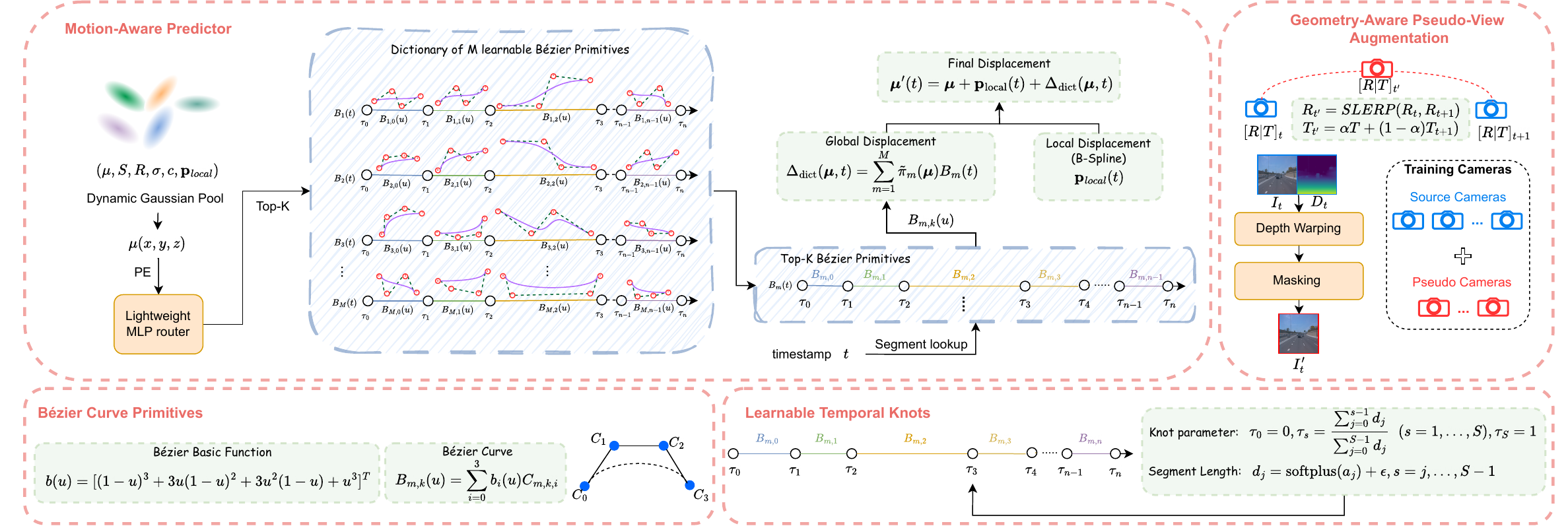}
    \caption{\textbf{Detailed architecture of MDGS}. A lightweight router selects the top-K motion primitives from a shared dictionary of piecewise cubic Bézier curves, evaluated at time t using learnable temporal knots, to form a global displacement, which is combined with a local B-spline term. We also apply geometry-aware pseudo-view augmentation via pose interpolation and depth warping to improve training robustness.}
    \label{detail_model}
\end{figure*}

Fig.~\ref{detail_model} further details the motion-aware predictor and the three proposed components. First, instead of learning independent global motion parameters for every Gaussian, we learn a shared dictionary of piecewise cubic Bézier motion primitives and let each Gaussian select a sparse top-K combination through a lightweight router conditioned on its 3D position. This imposes an inductive bias that Gaussians belonging to the same rigid object should share similar motion primitives, reducing redundancy and encouraging coherent object-level trajectories. Second, we introduce learnable temporal knots that adaptively reparameterize time, allowing the model to allocate more temporal resolution to difficult intervals (e.g., fast motion, occlusions) and less to near-static periods. Third, we incorporate a geometry-aware pseudo-view augmentation branch that synthesizes intermediate supervision at a timestamp $t'$ by warping adjacent frames using depth and interpolated camera poses, and filtering unreliable pixels via a consistency-based uncertainty mask. Together, these components provide motion sharing, adaptive temporal capacity, and denser supervision that improve temporal stability and reduce motion artifacts.


\subsection{Background: Dynamic Gaussian Splatting in AD-GS}
\label{sec:adgs_bg}

A dynamic 3D Gaussian is parameterized by center $\mu\in\mathbb{R}^3$, covariance, opacity, and appearance features. It is rendered via differentiable Gaussian rasterization. For dynamic scenes, the center evolves with normalized time $t\in[0,1]$:
\begin{equation}
\mu'(t) = \mu + \Delta(t).
\end{equation}
AD-GS \cite{ad_gs} decomposes $\Delta(t)$ into a global component (modeled by a fixed sinusoidal basis) and a local component (modeled by B-splines). In this work, we retain the local B-spline motion from AD-GS  \cite{ad_gs} and replace only the global sinusoidal term with a learnable shared motion dictionary.


\subsection{Motion Dictionary Learning}
\label{sec:dict_motion}
In driving scenes, many Gaussians belong to the same rigid object and therefore share highly correlated motion. Learning independent global coefficients per Gaussian is parameter redundant and can encourage overfitting. We instead learn a compact set of global motion primitives and let each Gaussian select a sparse mixture of primitives.


\subsubsection{Shared Bézier Motion Primitives}
\label{sec:bezier_bank}

We introduce a shared set of motion primitives that capture common object trajectories in driving scenes. Instead of assigning each Gaussian an independent global motion function, we learn a compact dictionary $\{B_m(t)\}_{m=1}^M$ and reuse these primitives across all object Gaussians. Each primitive is a piecewise cubic Bézier curve \cite{baydas2019defining} defined over $S$ temporal segments, which provides smooth and expressive motion while remaining simple to evaluate and optimize.

\textbf{Control points.}
A cubic Bézier segment is parameterized by four control points. We store all control points in a single learnable tensor
\begin{equation}
C^{xyz}=\{P^{(m,k)}_i\}\in \mathbb{R}^{M \times S \times 4 \times 3},
\end{equation}
where $P^{(m,k)}_i\in\mathbb{R}^3$ denotes the $i$-th control point of segment $k$ in primitive $m$, and $C^{xyz}_{m,k,i}\equiv P^{(m,k)}_i$.

Similarly, we maintain separate control-point tensors $C^{sh}$ and $C^{rot}$ for the appearance (spherical harmonics) and rotation channels, each following the same piecewise cubic Bézier parameterization as $C^{xyz}$.


\textbf{Piecewise evaluation over time.}
Given normalized time $t\in[0,1]$, we select a segment index $k\in\{0,\dots,S-1\}$ and compute a local coordinate $u\in[0,1]$ within that segment (Sec.~\ref{sec:learnable_knots}). The primitive displacement at time $t$ is then:
\begin{equation}
B_m(t)=B_{m,k}(u)=\sum_{i=0}^{3} b_i(u)\,C^{xyz}_{m,k,i}.
\label{eq:bezier_eval}
\end{equation}
Intuitively, $B_m(t)$ acts as a global motion suggestion shared across many Gaussians, while each Gaussian will later choose only a small subset of these suggestions via sparse routing.

\subsubsection{Sparse Router for Primitive Selection}
\label{sec:router}

Each object Gaussian chooses a sparse subset of primitives based on its initial center $x_0=\mu$. We apply a positional encoding $\gamma(\cdot)$ to $x_0$ and feed it into a multilayer perceptron (MLP) router $f_\theta$ to obtain logits over the $M$ primitives:
\begin{equation}
\begin{split}
\ell(x_0)&=f_\theta(\gamma(x_0))\in\mathbb{R}^M,\\
\pi(x_0)&=\mathrm{Softmax}\big(\ell(x_0)/\rho \big)\in\mathbb{R}^M.
\end{split}
\label{eq:router_softmax}
\end{equation}
Here, $\pi_m(x_0)$ is the soft selection weight for primitive $m$. $\rho$ is the router temperature.

\textbf{top-K Selection.}
To encourage specialization and reduce redundancy, we keep only the top-K primitive weights and renormalize:
\begin{equation}
\tilde{\pi}_m(x_0)
=
\frac{\pi_m(x_0)\cdot \mathbb{I}\!\left[m\in \mathrm{TopK}(\pi(x_0))\right]}
{\sum_{j\in \mathrm{TopK}(\pi(x_0))}\pi_j(x_0)+\epsilon}.
\label{eq:topk_renorm}
\end{equation}
This yields a sparse mixture where each Gaussian effectively uses only a few motion primitives, improving interpretability and preventing overly smooth average motion.

\subsubsection{Composing Dictionary Motion with Local B-spline.}
\label{sec:compose}

The dictionary-based global displacement is computed as a sparse mixture of primitive displacements:
\begin{equation}
\Delta_{\text{dict}}(x_0,t) = \sum_{m=1}^{M} \tilde{\pi}_m(x_0)\, B_m(t).
\label{eq:dict_mix}
\end{equation}
We keep the local B-spline term $p_{\text{local}}(t)$ unchanged like AD-GS \cite{ad_gs} and define the final Gaussian center trajectory as:
\begin{equation}
\mu'(t) = \mu + p_{\text{local}}(t) + \Delta_{\text{dict}}(x_0,t).
\label{eq:final_motion}
\end{equation}
In this formulation, $p_{\text{local}}(t)$ captures fine-grained local refinements (e.g., small deviations due to noisy self-supervision), while $\Delta_{\text{dict}}(x_0,t)$ provides a compact, shared, and reusable representation of global motion.

\subsection{Learnable Temporal Knots}
\label{sec:learnable_knots}

\textbf{Motivation.}
Uniform temporal segmentation allocates equal capacity to all time intervals, despite highly non-uniform motion difficulty in driving scenes (e.g., sudden accelerations, occlusions). We therefore learn the knot locations to adaptively distribute temporal resolution.

\textbf{Monotonic knot parameterization.}
We introduce unconstrained parameters $\{a_i\}_{i=1}^{S}$ and convert them into positive segment lengths using softplus:
\begin{equation}
d_i=\mathrm{Softplus}(a_i)+\varepsilon,\qquad d_i>0,
\end{equation}
then compute normalized cumulative sums to obtain knots $\tau\in[0,1]^{S+1}$:
\begin{equation}
\begin{split}
\tau_0 &= 0, \\
\tau_i &= \frac{\sum_{j=1}^{i} d_j}{\sum_{j=1}^{S} d_j} \quad (i=1,\dots,S), \\
\tau_S &= 1.
\end{split}
\label{eq:knots}
\end{equation}
This guarantees strictly increasing knots while remaining fully differentiable.

\textbf{Segment lookup and local coordinate.}
Given time $t\in[0,1)$, we find the segment index $k$ such that $\tau_k\le t<\tau_{k+1}$, and compute:
\begin{equation}
u=\frac{t-\tau_k}{\tau_{k+1}-\tau_k+\epsilon}.
\label{eq:local_u}
\end{equation}
The pair $(k,u)$ is used in Eq.~\eqref{eq:bezier_eval} to evaluate the Bézier primitive at time $t$.

\subsection{Regularization for Stable Dictionary Learning}
\label{sec:regularization}

Learning shared primitives with sparse routing can suffer from mode collapse (few primitives dominate) or degenerate knots (segments collapsing). We adopt several regularizations as below: 

\textbf{Segment continuity.}
We encourage continuity across adjacent Bézier segments by penalizing mismatches between the last control point of segment $s$ and the first control point of segment $s{+}1$:
\begin{equation}
\mathcal{L}_{\text{c1}}
=
\frac{1}{M(S-1)}\sum_{m=1}^{M}\sum_{s=0}^{S-2}
\left\|C^{xyz}_{m,s,3}-C^{xyz}_{m,s+1,0}\right\|_2^2.
\end{equation}

\textbf{Curvature smoothness.}
We penalize large second-order differences along sampled points on each Bézier segment to discourage oscillatory trajectories:
\begin{equation}
\mathcal{L}_{\text{curv}}
=
\mathbb{E}_{m,s,u}\left[\left\|\frac{\partial^2}{\partial u^2} B_{m,s}(u)\right\|_2^2\right].
\end{equation}

\textbf{Diversity of primitives.}
To prevent primitives from collaps- ing to similar trajectories, we apply this regularization independently to each attribute $ a \in \{xyz, sh, rot\}$. For each attribute, we sample the corresponding primitive trajectory, normalize it, form a Gram matrix $G^{(a)}$, and penalize deviation from the identity:
\begin{equation}
    \mathcal{L}_{\text{div}}^{(a)} = \left\| G^{(a)} - I \right\|_F^2, 
\qquad a \in \{xyz, sh, rot\}.
\label{eq:diversity}
\end{equation}

\textbf{Router load balancing.}
Top-$K$ selection (Eq.~\eqref{eq:topk_renorm}) is non-differentiable and can route most Gaussians to a few primitives, leaving the others under-trained. Following the auxiliary balancing loss of sparse mixture-of-experts \cite{fedus2022switch}, let $P_m=\frac{1}{N}\sum_{i=1}^{N}\pi_m(x_{0,i})$ be the mean routing probability of primitive $m$ over the $N$ dynamic Gaussians, and
\begin{equation}
f_m=\frac{M}{K}\,\mathrm{sg}\!\left[\frac{1}{N}\sum_{i=1}^{N}\mathbb{I}\!\left[m\in \mathrm{TopK}(\pi(x_{0,i}))\right]\right]
\end{equation}
the fraction of Gaussians hard-assigned to primitive $m$, where $\mathrm{sg}[\cdot]$ denotes stop-gradient. The load-balancing loss is
\begin{equation}
\mathcal{L}_{\text{load}}=\sum_{m=1}^{M} f_m\,P_m ,
\label{eq:load}
\end{equation}
which is minimized when primitives are used uniformly, with gradients flowing to the router through $P_m$. Before top-$K$ routing is activated, we instead use the soft form $\frac{1}{M}\sum_{m=1}^{M}\big(P_m-\tfrac{1}{M}\big)^2$ to avoid early router collapse.

\textbf{Loss-driven knot regularization.}
Uniform temporal segmentation allocates equal modeling capacity to all time intervals, although motion difficulty is highly non-uniform in driving scenes. To explicitly encourage the learned knots to focus more segments on difficult moments, we maintain an estimate of temporal difficulty using an exponential moving average (EMA) over training losses.
Specifically, we discretize $t\in[0,1]$ into $T$ bins and accumulate a per-bin difficulty score $w_{\text{grid}}\in\mathbb{R}^{T}$, updated at each iteration by the current scalar reconstruction loss $\ell$ at time $t$:
\begin{equation}
w_{\text{grid}}[j] \leftarrow \text{EMA}\big(w_{\text{grid}}[j],\, \ell \big),\qquad
j = \left\lfloor t \cdot T \right\rfloor.
\end{equation}
We then normalize and sharpen the resulting difficulty distribution (with exponent $\gamma>1$) so that high-loss bins receive larger mass:
\begin{equation}
\hat{w}_{\text{grid}}[j] =
\frac{\big(w_{\text{grid}}[j]\big)^{\gamma}}{\sum_{k=1}^{T}\big(w_{\text{grid}}[k]\big)^{\gamma}}.
\end{equation}

Given the current learnable knots $\tau=\{\tau_s\}_{s=0}^{S}$, each segment $s$ covers an interval $[\tau_s,\tau_{s+1})$ with length $\Delta\tau_s=\tau_{s+1}-\tau_s$.
We integrate the difficulty distribution over each segment to obtain a target per-segment mass:
\begin{equation}
p^{*}_s
=
\sum_{j=1}^{T}
\hat{w}_{\text{grid}}[j]\cdot \mathbb{I}\!\Big[\tfrac{j+\tfrac{1}{2}}{T}\in[\tau_s,\tau_{s+1})\Big],
\qquad
p^{*}\in\mathbb{R}^{S},
\end{equation}
and renormalize so that $\sum_s p^{*}_s = 1$.
Intuitively, $p^{*}_s$ represents how much ``difficulty mass'' lies inside segment $s$.

We encourage the segment length distribution $q_s = \frac{(\Delta\tau_s)^{-1}}{\sum_r (\Delta\tau_r)^{-1}}$ to match this target distribution using a KL divergence:
\begin{equation}
\mathcal{L}_{\text{knot}}
=
\mathrm{KL}\big(p^{*}\,\|\,q\big)
=
\sum_{s=0}^{S-1} p^{*}_s
\log\frac{p^{*}_s}{q_s+\epsilon}.
\label{eq:knot_kl}
\end{equation}
Minimizing Eq.~\eqref{eq:knot_kl} reduces $\Delta\tau_s$ (allocating more temporal resolution) for segments that contain higher loss mass, and allows easy intervals to be covered by longer segments, thereby adapting temporal capacity to motion complexity.

\textbf{Knot separation.}
To prevent degenerate solutions where one or more segments collapse to near-zero length, we additionally impose a minimum-spacing penalty:
\begin{equation}
\mathcal{L}_{\text{min-gap}}
=
\frac{1}{S}\sum_{s=0}^{S-1}\max\big(0,\, \delta - (\tau_{s+1}-\tau_s)\big),
\end{equation}
where $\delta$ is a small constant. Finally, we use
\begin{equation}
\mathcal{L}_{\text{knot}} \leftarrow \mathcal{L}_{\text{knot}} + \lambda_{\text{gap}}\mathcal{L}_{\text{min-gap}}.
\end{equation}
Together, these terms drive the knot locations to allocate more segments to difficult time intervals while maintaining valid, non-collapsed segmentation.

\subsection{Geometry-Aware Pseudo-View Augmentation}
\label{sec:pseudo_view}

\textbf{Motivation.}
Sparse temporal sampling and limited viewpoints can destabilize optimization in dynamic scenes, especially when objects move rapidly between adjacent frames. Motivated by Monodepth2 \cite{godard2019digging}, we synthesize intermediate pseudo views at an intermediate timestamp $t'$ between two adjacent frames $(t, t{+}1)$, providing additional supervision without extra annotations. The core idea is to warp both images $I_t$ and $I_{t+1}$ to the pseudo view at $t'$, then estimate per-pixel uncertainty by checking the consistency between the two warped images, and finally use only reliable pixels as pseudo supervision.

\textbf{Pseudo pose at timestamp $t'$.}
Let the camera poses at timestamps $t$ and $t{+}1$ be $(R_t, T_t)$ and $(R_{t+1}, T_{t+1})$. We compute the pseudo pose at $t'$ by interpolating rotations with SLERP and translations linearly:
\begin{equation}
\begin{split}
R_{t'}&=\mathrm{SLERP}(R_t, R_{t+1}; \alpha), \\
T_{t'}&= \alpha T_t + (1-\alpha) T_{t+1},
\end{split}
\end{equation}
where $\alpha\in(0,1)$ corresponds to the relative position of $t'$ between $t$ and $t{+}1$ (i.e., $t'=(1-\alpha)t+\alpha(t{+}1)$).

\textbf{Depth-based warping from $t$ and $t{+}1$ to $t'$.}
Given camera intrinsics $K_{cam}$ and depth maps $D_t$ and $D_{t+1}$ (obtained from Depth Anything v2 \cite{yang2024depth} and scale-aligned to LiDAR), we warp both source images to the pseudo camera at timestamp $t'$. Concretely, we backproject pixels from the source view to 3D using depth, transform the 3D points into the pseudo camera frame with the relative pose, and reproject them to obtain a sampling grid for differentiable warping. This produces two warped images in the pseudo view, denoted as $I_{t\rightarrow t'}$ and $I_{t+1\rightarrow t'}$, which are later used to construct the pseudo target image and its reliability mask. Since Depth Anything V2 predicts depth with an unknown scale, we recover metric scale per frame by aligning the prediction $\tilde D_t$ to the projected LiDAR depth with a median scale computed over valid non-sky pixels, and use for back-projection.

\textbf{Visibility and uncertainty estimation.}
Warping can be unreliable in occluded regions, sky areas, or pixels with inaccurate depth. We first compute visibility masks $M_{t\rightarrow t'}$ and $M_{t+1\rightarrow t'}$ by checking (i) in-bounds reprojection and (ii) non-sky regions, and we smooth them with a small Gaussian filter to reduce boundary artifacts. To estimate per-pixel uncertainty, we compare the two warped images in the pseudo view:
\begin{equation}
U_{t'}(p)=\left\| I_{t\rightarrow t'}(p)-I_{t+1\rightarrow t'}(p)\right\|_1.
\label{eq:uncertainty}
\end{equation}
Pixels with large disagreement are likely affected by occlusion or depth/pose errors. We therefore define a reliability mask:
\begin{equation}
M_{t'}(p)= M_{t\rightarrow t'}(p)\wedge M_{t+1\rightarrow t'}(p)\wedge \mathbb{I}\left[U_{t'}(p) < \eta\right],
\label{eq:reliable_mask}
\end{equation}
where $\eta$ is a fixed threshold.

\textbf{Pseudo target image at $t'$.}
We construct a pseudo target image by selecting a warped pixel from the more reliable source (or using a simple preference rule), and supervise only on reliable pixels:
\begin{equation}
I_{t'}(p)=
\begin{cases}
I_{t\rightarrow t'}(p), & \text{if } M_{t\rightarrow t'}(p)=1,\\
I_{t+1\rightarrow t'}(p), & \text{otherwise},
\end{cases}
\end{equation}

\textbf{Training with pseudo views.}
We treat $(R_{t'},T_{t'})$ as an additional training camera and render the current Gaussians to obtain $\hat{I}_{t'}$. We apply a masked photometric loss:
\begin{equation}
\mathcal{L}_{\text{pseudo}} = \sum_{p} M_{t'}(p)\,\left\|\hat{I}_{t'}(p)-I_{t'}(p)\right\|_1.
\end{equation}

\section{Training Objective}
\subsection{RGB Reconstruction Loss}
\label{sec:supp_rgb}

Given rendered image $\hat{I}$ and ground truth $I$, we use a weighted combination of L1 and DSSIM (same as the baseline protocol):
\begin{equation}
\mathcal{L}_{\text{rgb}}
=
(1-\lambda_{\text{dssim}})\,\lambda_{l1}\,\|\hat{I}-I\|_1
+
\lambda_{\text{dssim}}\,(1-\mathrm{SSIM}(\hat{I},I)).
\end{equation}

\subsection{Auxiliary Self-supervision Losses}
\label{sec:supp_aux}

For real frames (non-pseudo), we additionally use depth/flow/object/sky supervision:
\begin{equation}
\mathcal{L}_{\text{aux}}
=
\lambda_{\text{depth}}\mathcal{L}_{\text{depth}}
+
\lambda_{\text{flow}}\mathcal{L}_{\text{flow}}
+
\lambda_{\text{sky}}\mathcal{L}_{\text{sky}}
+
\lambda_{\text{obj}}\mathcal{L}_{\text{obj}}.
\end{equation}
Depth supervision is applied on inverse-depth (as in the baseline). Flow supervision uses rendered flow and pseudo flow labels. Sky/object losses are implemented as binary classification losses on sky/object masks following the baseline pipeline.





\subsection{Dictionary and Knot Regularizers}
\label{sec:supp_dictreg}

When using the Bézier bank, we add:
\begin{equation}
\begin{split}
\mathcal{L}_{\text{dict}}
=
\lambda_{\text{c1}}\mathcal{L}_{\text{c1}}
+
\lambda_{\text{curv}}\mathcal{L}_{\text{curv}}
+
\lambda_{\text{load}}\mathcal{L}_{\text{load}}
+
\lambda_{\text{knot}}\mathcal{L}_{\text{knot}}
+ \\
\lambda_{\text{div-xyz}}\mathcal{L}_{\text{div-xyz}}
+
\lambda_{\text{div-sh}}\mathcal{L}_{\text{div-sh}}
+
\lambda_{\text{div-rot}}\mathcal{L}_{\text{div-rot}}
.
\end{split}
\end{equation}
Here, $\mathcal{L}_{\text{c1}}$ enforces segment continuity, $\mathcal{L}_{\text{curv}}$ discourages oscillatory trajectories, $\mathcal{L}_{\text{div-*}}$ encourages primitive diversity, $\mathcal{L}_{\text{load}}$ discourages router collapse, and $\mathcal{L}_{\text{knot}}$ implements the loss-driven knot regularization with a minimum-gap constraint.

\subsection{Final Objective}
\label{sec:supp_total}

The complete training objective is:

\begin{equation}
\mathcal{L}
=
\mathcal{L}_{\text{rgb}}
+
\mathcal{L}_{\text{aux}}
+
\mathcal{L}_{\text{pseudo}}
+
\mathcal{L}_{\text{dict}}.
\end{equation}

\section{Experiments}
\label{sec:experiments}

\subsection{Datasets and Evaluation Metrics}
\label{sec:datasets_protocol}

We evaluate on two widely used autonomous driving benchmarks: Waymo Open Dataset \cite{waymo} and nuScenes \cite{nuscenes}. We follow the processed data format and evaluation protocol used in prior dynamic Gaussian splatting works \cite{ad_gs,street_gaussian}. Both datasets provide calibrated multi-view camera streams with timestamps, and we use the standard per-frame pseudo supervision signals (depth, optical flow, dynamic-object mask, and sky mask) as in~\cite{ad_gs}. For Waymo, we use 8 driving sequences captured by a single camera (front view), each containing substantial dynamic objects and ego-motion. We render and train at a high resolution of $1920 \times 1280$. Following \cite{street_gaussian,ad_gs}, we hold out every $4$-th frame for evaluation and use the remaining frames for training. For nuScenes, we follow the standard multi-camera setting in baseline. We evaluate on 6 sequences captured by three cameras (front, front-left, front-right), each containing 60 frames, with resolution $1600 \times 900$. 
We adopt the standard novel-view synthesis metrics: \textbf{PSNR}~$\uparrow$, \textbf{SSIM}~$\uparrow$, and \textbf{LPIPS}~$\downarrow$ computed between rendered images and ground-truth images on the evaluation frames. All experiments are conducted on a single RTX 3090 GPU and trained for $60{,}000$ iterations following the same optimization schedule as the baseline.
\subsection{Implementation Details}
\label{sec:implementation}

\textbf{Initialization signals.}
We initialize 3D Gaussians using LiDAR-projected points and additional SfM points from COLMAP \cite{schonberger2016structure} when available. Specifically, we run COLMAP to obtain sparse SfM points and merge them with LiDAR points for more stable initialization, following the pipeline.

\textbf{Per-frame self-supervision signals.}
For training, we use per-frame pseudo labels that are generated offline:
\begin{itemize}
    \item \textbf{Monocular depth prior.} We use Depth Anything v2 \cite{yang2024depth} to predict monocular depth for each frame, which is used as a depth prior during self-supervised optimization.
    \item \textbf{Semantic/object mask and sky mask.} We use Grounded-SAM-2 \cite{ren2024grounded} to obtain segmentation masks of dynamic objects and to derive sky masks. The dynamic object masks are used for static/dynamic separation and for masking unreliable regions during training.
    \item \textbf{Optical flow pseudo labels.} We use Co-Tracker3 \cite{karaev2025cotracker3} to generate optical flow pseudo labels between frames. These flow labels provide temporal supervision for dynamic regions and help constrain motion learning.
\end{itemize}
All supervision signals (depth/flow/object/sky) follow the same generation procedure as the baseline protocol, and we keep the same train/test splits to ensure fair comparison.

\textbf{Motion Dictionary.}
We use $M=8$ shared motion atoms (cubic Bézier curves) and choose $top-K=3$ atoms per object Gaussian via a router MLP.
We set the number of temporal segments to $S = \lfloor N_\text{frames}/2 \rfloor$ for each scene.
The router input is the Gaussian 3D position $(x,y,z)$ (with positional encoding), and the router temperature is annealed during training. Dynamic-object mask in the initialization phase is generated by Grounded-SAM-2 \cite{ren2024grounded}. 


\textbf{Pseudo-view augmentation.}
We augment training with pseudo frames generated between temporally adjacent real frames.
In our runs, we generate one midpoint pseudo frame ($\alpha{=}0.5$) per adjacent pair.
Pseudo frames are inserted into the training camera pool and optimized jointly with real frames.

\subsection{Quantitative Results}
\label{sec:quantitative_results}

\textbf{nuScenes.}
As shown in Table~\ref{tab:nuscenes_quant}, our method (MDGS) achieves the best overall reconstruction quality on nuScenes in terms of PSNR and SSIM, reaching \textbf{31.31} PSNR and \textbf{0.928} SSIM. While AD-GS obtains the best LPIPS score (\textbf{0.164}), MDGS remains competitive with a second-best LPIPS of \underline{0.171}. These results indicate that replacing per-Gaussian global motion with a shared motion dictionary improves fidelity under the multi-camera nuScenes setting, while preserving strong perceptual quality.

\begin{table}[H]
\caption{\textbf{Results on nuScenes~\cite{nuscenes}}. All methods in this table are trained in a self-supervised setting (do not rely on 3D annotations like 3D boxes/tracks). Best: \textbf{Bold}, second-best: \underline{underline}.}
\label{tab:nuscenes_quant}
\begin{tabular}{lrccc}
\toprule
Model & Venue & PSNR $\uparrow$ & SSIM $\uparrow$ & LPIPS $\downarrow$ \\
\midrule
EmerNeRF~\cite{yang2023emernerf} & ICLR'24 & 27.17 & 0.853 & 0.268 \\
Grid4D~\cite{xu2024grid4d} & NeurIPS'24 & 30.29 & 0.920 & 0.172 \\
AD-GS \cite{ad_gs} & ICCV'25 & \underline{31.06}    & \underline{0.925}    & \textbf{0.164} \\
PVG~\cite{chen2026periodic} & IJCV'26 & 29.49 & 0.900 & 0.211 \\
MDGS (Ours) &
                         & \textbf{31.31} 
                         & \textbf{0.928} 
                         & \underline{0.171} \\
\bottomrule
\end{tabular}
\end{table}

\textbf{Waymo.}
Table~\ref{tab:waymo_quant} shows results on Waymo under the StreetGS protocol. Among self-supervised approaches (i.e., without human-provided 3D annotations), MDGS achieves the best overall performance, obtaining the highest PSNR (\textbf{34.059}), the best SSIM (\textbf{0.931}), and the best PSNR$^{*}$ on dynamic objects (\textbf{28.78}). In terms of LPIPS, AD-GS attains the best value (\textbf{0.228}), while MDGS achieves the second-best (\underline{0.230}). These results indicate that our structured motion modeling not only improves overall reconstruction quality and structural consistency, but also yields notably better rendering fidelity on dynamic objects, while remaining highly competitive in perceptual quality (LPIPS), under the same self-supervised training conditions.

\begin{table}[H]
\centering
\caption{\textbf{Result on Waymo~\cite{waymo}}. The column ``3D Sup'' marks whether a method relies on human-provided 3D annotations (3D boxes/tracks). PSNR$^{*}$ means the metric computed only on dynamic objects. Best: \textbf{Bold}, second-best: \underline{underline}. Ranked among methods without 3D supervision.}
\label{tab:waymo_quant}
\setlength{\tabcolsep}{5pt}
\renewcommand{\arraystretch}{1.08}
\resizebox{\columnwidth}{!}{
\begin{tabular}{lrccccc}
\toprule
Model & Venue & 3D Sup & PSNR $\uparrow$ & SSIM $\uparrow$ & LPIPS $\downarrow$ & PSNR$^{*}$\\
\midrule
StreetGS~\cite{street_gaussian} & ECCV'24 & \checkmark & 33.97 & 0.926 & 0.227 & 28.50 \\
4DGF~\cite{fischer2024dynamic}  &  NeurIPS'24 & \checkmark & 34.64 & 0.940 & 0.244 & 29.77  \\
\midrule
EmerNeRF~\cite{yang2023emernerf} & ICLR'24 & \xmark & 31.32 & 0.881 & 0.301 & 21.80 \\
Grid4D~\cite{xu2024grid4d} & NeurIPS'24 & \xmark & 32.19 & 0.921 & 0.253 & 22.77 \\
AD-GS~\cite{ad_gs}  &  ICCV'25 & \xmark & \underline{33.91} & \underline{0.927} & \textbf{0.228} & \underline{27.41} \\
PVG~\cite{chen2026periodic} & IJCV'26 & \xmark & 29.54 & 0.895 & 0.266 & 21.56 \\
MDGS (Ours) & & \xmark &
\textbf{34.059} &
\textbf{0.931} &
\underline{0.230} & 
\textbf{28.78}
\\
\bottomrule
\end{tabular}
}
\end{table}

\subsection{Qualitative Results}
\label{sec:qualitative}

\begin{figure}[H]
    \centering
\includegraphics[width=\linewidth]{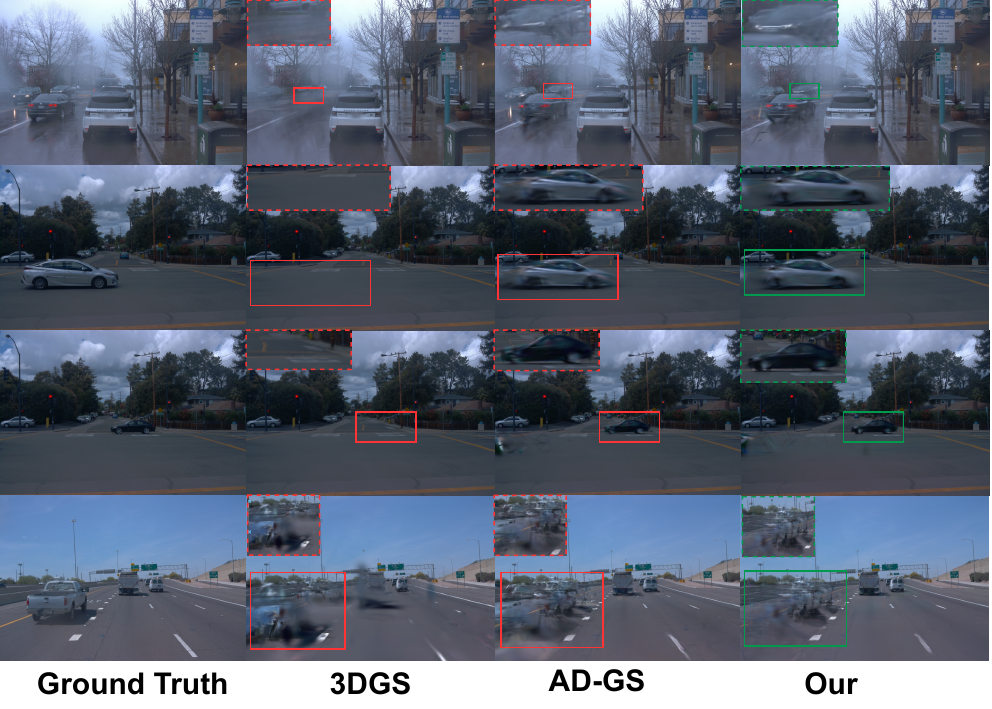}
    \caption{\textbf{Waymo Qualitative Results}. We compare novel-view renderings with 3DGS\cite{3dgs}, AD-GS\cite{ad_gs}, and our method. Our results reduce motion-induced artifacts (ghosting/trailing) on fast-moving objects, as highlighted in the cropped regions.}
    \label{waymo_qualitative}
\end{figure}

\begin{figure}[!t]
    \centering
    \includegraphics[width=\linewidth]{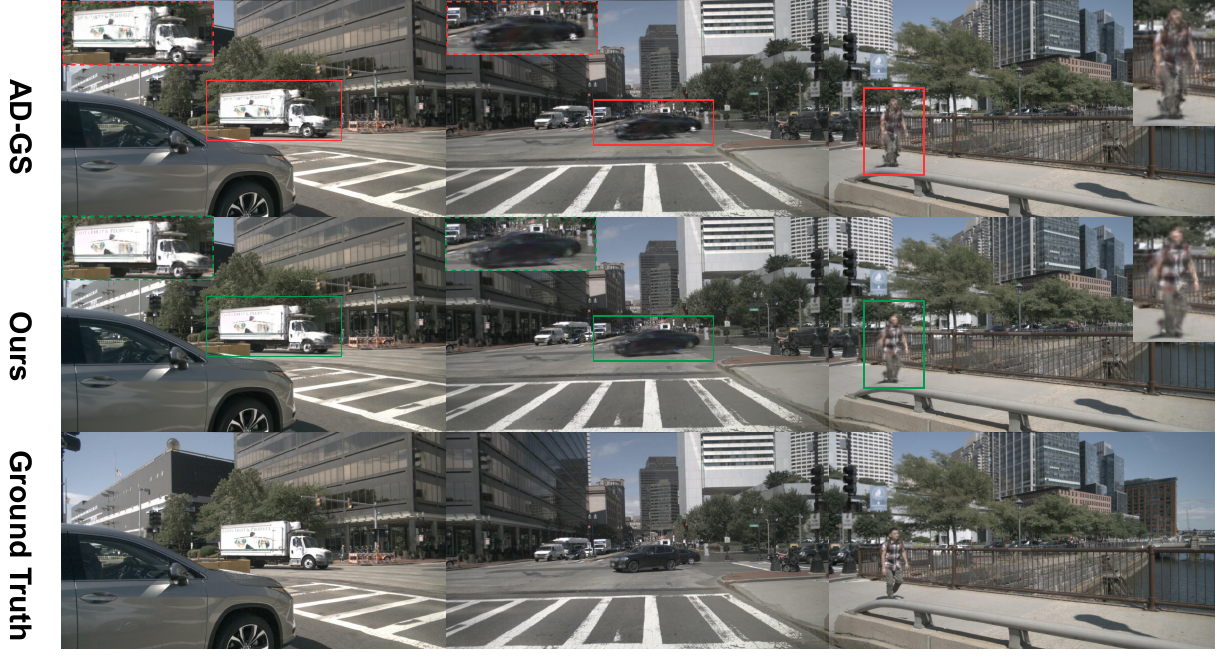}
    \caption{\textbf{nuScenes Qualitative Results}. Compared to AD-GS\cite{ad_gs}, our method produces cleaner dynamic object boundaries and fewer ghosting artifacts.}
    \label{nusc_qualitative}
    \vspace{-3mm}
\end{figure}

Figures \ref{waymo_qualitative} and \ref{nusc_qualitative} show representative novel view renderings on driving scenes, comparing ground truth, 3DGS \cite{3dgs}, AD-GS \cite{ad_gs}, and our method. In the highlighted regions on Waymo (Fig.~\ref{waymo_qualitative}), AD-GS tends to produce ghosting and duplicated silhouettes when rapid motion is difficult to fit, leading to blurry trails around vehicles, whereas 3DGS fails to model moving objects. By contrast, our shared motion dictionary with sparse routing encourage object-level motion, allowing the motion-aware predictor to follow object trajectories more accurately and resulting in sharper boundaries and reduced trailing artifacts. On nuScenes (Fig.~\ref{nusc_qualitative}), we observe similar improvements under multi-camera motion and occlusions: AD-GS may introduce transient artifacts near occlusion boundaries, while our method better suppresses these inconsistencies and yields cleaner reconstructions. These qualitative results support the quantitative gains and demonstrate that structured motion sharing and pseudo-view supervision produce more stable appearance across time.

Notably, the advantage is most evident on \textbf{fast and very fast-moving objects}. When objects undergo large frame-to-frame displacements, AD-GS \cite{ad_gs} is more likely to break temporal consistency, resulting in motion streaks, duplicated contours, or flickering appearance. Our structured motion sharing and pseudo-view supervision substantially mitigate these failure modes, producing more stable object shapes and appearance over time, as seen in the zoomed-in regions. Overall, our results exhibit fewer motion-induced artifacts and improved temporal coherence on \textbf{fast and very fast-moving objects}.

\subsection{Ablation Studies}


\begin{table}[H]
    \centering
    \caption{\textbf{Ablation Study.} Ablation of the proposed components on Waymo (scene-150) and nuScenes (scene-0242). Best: \textbf{Bold}, second-best: \underline{underline}.}
    \label{tab:ablation}
    \vspace{-2mm}
    \setlength{\tabcolsep}{5pt}
    \renewcommand{\arraystretch}{1.08}
    \resizebox{\columnwidth}{!}{
    \begin{tabular}{ccc|ccc|ccc}
        \toprule
        \multicolumn{3}{c|}{Components} &
        \multicolumn{3}{c|}{Waymo (scene 150)} &
        \multicolumn{3}{c}{nuScenes (scene 0242)} \\
        \cmidrule(lr){1-3}\cmidrule(lr){4-6}\cmidrule(lr){7-9}
        MDL & LTK & PA &
        PSNR$\uparrow$ & SSIM$\uparrow$ & LPIPS$\downarrow$ &
        PSNR$\uparrow$ & SSIM$\uparrow$ & LPIPS$\downarrow$ \\
        \midrule
        \checkmark &  &  & 28.697 & 0.909 & 0.305 & 29.537 & \underline{0.925} & \textbf{0.201} \\
        \checkmark & \checkmark &  & \underline{28.861} & \underline{0.912} & \underline{0.304} & \underline{29.714} & 0.924 & \textbf{0.201} \\
        \checkmark & \checkmark & \checkmark & \textbf{29.251} & \textbf{0.914} & \textbf{0.302} & \textbf{30.447} & \textbf{0.933} & \underline{0.202} \\
        \bottomrule
    \end{tabular}
    }
    \vspace{-3mm}
\end{table}

\begin{figure}[!t]
    \centering
    \includegraphics[width=\linewidth]{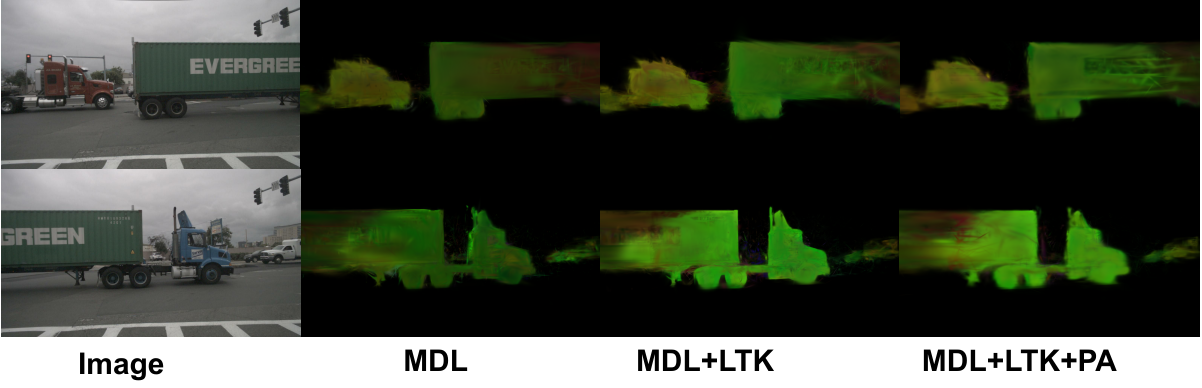}
    \caption{\textbf{Flow visualization}. We visualize novel-view flow for different settings. Adding LTK and PA reduces noise and improves flow continuity on moving objects.}
    \label{fig:ablation_flow}
    \vspace{-3mm}
\end{figure}

We conduct an ablation study in Table~\ref{tab:ablation} to isolate the contributions of each proposed component: Motion Dictionary Learning (MDL), Learnable Temporal Knots (LTK), and Pseudo-view Augmentation (PA). We start from the MDL-enabled setting, which is the minimal configuration of our framework. From this starting point, we progressively add LTK and PA to analyze their contributions.


\textbf{Effect of Learnable Temporal Knots.}
Adding LTK further improves reconstruction quality, most notably on Waymo where PSNR increases from $28.697$ to $28.861$ and SSIM increases from $0.909$ to $0.912$. On nuScenes, LTK also improves PSNR ($29.537$ to $29.714$), this supports our motivation that temporal difficulty is highly non-uniform and that reallocating temporal modeling capacity to harder intervals improves motion fitting and rendering fidelity.

\textbf{Effect of Pseudo-view Augmentation.}
Finally, introducing PA provides additional gains, improving PSNR and SSIM on Waymo (PSNR: $28.861$ to $29.251$, SSIM: $0.912$ to $0.914$) and improving PSNR on nuScenes ($29.714$ to $30.447$). These improvements suggest that pseudo views stabilize optimization under sparse temporal sampling, especially for fast-moving objects. Overall, the full model combining MDL, LTK, and PA achieves the best performance on both sequences, confirming that the three components are complementary.

Figure~\ref{fig:ablation_flow} visualizes the novel-view flow used for self-supervision under different ablations. With MDL only, the predicted flow on dynamic objects is less stable, showing inconsistent regions and noisy boundaries. Introducing learnable temporal knots (MDL+LTK) improves temporal alignment, producing cleaner and more contiguous flow on the moving truck. With pseudo-view augmentation (MDL+LTK+PA), the flow becomes the most coherent and complete, especially around object boundaries, indicating that intermediate pseudo supervision helps stabilize motion learning and reduces ambiguity in fast-motion areas.


\section{Limitations}
Although MDGS improves motion stability and reduces artifacts under a fully self-supervised setting, there remains a clear performance gap between self-supervised methods and approaches that leverage manual 3D annotations or tracking (e.g., 3D bounding boxes and object tracklets). On Waymo, 4DGF \cite{fischer2024dynamic}, which uses 3D supervision, still achieves higher PSNR, SSIM, and PSNR$^{*}$, while MDGS is competitive with StreetGS \cite{street_gaussian}, which also uses 3D supervision. This gap is particularly evident in highly dynamic scenes with severe occlusions or large inter-frame displacement, where pseudo supervision (depth/flow/masks) can be noisy or inconsistent and limits the upper bound of reconstruction quality.

\section{Conclusion}
\label{sec:conclusion}

In this paper, we presented MDGS, a self-supervised framework for dynamic driving scene reconstruction that models object motion using a shared dictionary of piecewise cubic Bézier primitives with sparse top-K routing. We further introduce learnable temporal knots and geometry-aware pseudo-view augmentation to improve motion modeling and training robustness. Experiments show consistent gains over strong self-supervised baselines, with reduced ghosting and sharper dynamic object boundaries.

\bibliographystyle{IEEEtran}
\bibliography{main}

\vfill

\end{document}